\documentclass[pdflatex,sn-nature]{sn-jnl}

\usepackage{graphicx}%
\graphicspath{{./}{nature_cities/}}
\usepackage{multirow}%
\usepackage{amsmath,amssymb,amsfonts}%
\usepackage{amsthm}%
\usepackage{mathrsfs}%
\usepackage[title]{appendix}%
\usepackage{xcolor}%
\usepackage{textcomp}%
\usepackage{manyfoot}%
\usepackage{booktabs}%
\usepackage{algorithm}%
\usepackage{algorithmicx}%
\usepackage{algpseudocode}%
\usepackage{listings}%
\theoremstyle{thmstyleone}%
\theoremstyle{thmstyletwo}%

\theoremstyle{thmstylethree}%

\begin{document}

\title[Property condition monitoring]{Auditable vision language model consensus for citywide property condition monitoring}


\author[1,2]{\fnm{Hossein} \sur{ZareMehrjerdi}}

\author[2,3]{\fnm{Aditya} \sur{Balu}}

\author*[4]{\fnm{Anuprit} \sur{Minhas}}\email{ajminhas@dmgov.org}

\author*[1,2,3]{\fnm{Baskar} \sur{Ganapathysubramanian}}\email{baskarg@iastate.edu}

\affil[1]{\orgdiv{Department of Electrical and Computer Engineering}, \orgname{Iowa State University}, \orgaddress{\city{Ames}, \state{IA}, \country{USA}}}

\affil[2]{\orgname{TrAC, Iowa State University}, \orgaddress{\city{Ames}, \state{IA}, \country{USA}}}

\affil[3]{\orgdiv{Department of Mechanical Engineering}, \orgname{Iowa State University}, \orgaddress{\city{Ames}, \state{IA}, \country{USA}}}

\affil[4]{\orgname{City of Des Moines, Development Services}, \orgaddress{\city{Des Moines}, \state{IA}, \country{USA}}}


\abstract{Property-condition surveys guide urban inspection and investment but are costly to repeat. With the City of Des Moines, we develop an auditable workflow in which three vision-language models independently apply the municipal rubric to street-level images. Each model returns a score, visible evidence and a rationale, which staff can audit against the image. We accept consensus assessments for monitoring and route disagreements to human review. In over 1,200 benchmark images, unanimous decisions covered 70.0\% of properties experts rated healthy or unhealthy with 96.3\% accuracy. We deployed the workflow on 66,701 residential properties citywide. The models agreed on 64.2\%, and the remaining 23,902 form a staff review queue with an audit log. Aggregated to 181 block groups, model scores correlated with the City's 2022 survey ($r$ = 0.73; 99\% within one condition band). We envision cities worldwide using this workflow to track neighborhood change and evaluate investments.}




\maketitle

\section{Introduction}\label{sec:introduction}

Residential property condition is an important indicator through which cities attempt to understand the health of a neighborhood. Exterior conditions provide cues for needed support and investment, and they are connected to broader research on neighborhood physical conditions, reputation and housing-market signaling \citep{skogan1990disorder,galster2001nature}. A long tradition of systematic social observation treats them as measurable features of the neighborhood environment \citep{sampson1999systematic,raudenbush1999ecometrics}. 
We return to this tension in the Discussion. In this work, we treat visible property condition as one operational signal that cities already use, and that must remain transparent and open to scrutiny when assessed at scale. Note that this signal is not an objective measure of neighborhood worth. For city governments, these indicators are \textit{operational inputs }for deciding where to inspect, where to spend resources, and how to evaluate whether neighborhood policies are associated with improvement or decline \citep{mallach2018empty,lind2016abating,kingsley1999building,cohen2019turning}. Such data are difficult to collect repeatedly at city scale. In-person and virtual audits require trained raters, quality control and substantial manual review effort, and reliability varies meaningfully across items and raters even under standardized protocols \citep{rundle2011using,bader2017promise,mooney2014validity}. In Des Moines, Iowa (the municipal partner in this study), the 2022 citywide property survey required 8 full-time staff and nearly 8,000 hours to score 74,535 properties. This cost, together with seasonal dependence, limits how often cities can update condition data and use them as feedback for ongoing policy decisions \citep{clarke2010using,odgers2012systematic}. Repeatable condition data are also relevant to urban sustainability, since adequate housing and sustainable settlement planning and management are both targets under Sustainable Development Goal 11 \citep{un2015transforming}. Tracking visible condition over time could inform work toward these targets, although it is a partial signal and does not measure housing adequacy. The challenge we address is shared by the many cities that already run rubric-based exterior-condition surveys. \textit{How can a city reassess visible property condition at scale, and repeatedly, while retaining the judgment and accountability those surveys embed?}

Street-level imagery and computer vision have expanded the possibility of scalable urban observation, measuring perceived safety, physical urban change, vacancy, streetscape quality and visible cues of investment and disinvestment \citep{biljecki2021street,naik2017computer,delisle2022deep,zhang2023urban,hwang2014divergent}. However, many of these approaches are narrow-task classifiers that require task-specific labels and provide limited explanation. This makes them a poor fit for municipal property assessment, where local scoring rubrics are ordinal, context-dependent and tied to visible reasons. Vision-language models \citep{radford2021learning} can instead interpret images through a written rubric, return structured text that explains the assigned score and process many images in parallel. For public-sector use, scale alone is not enough. Urban sensing systems can change how places are observed, classified and acted upon, and automated assessments that inform inspections, revitalization programs or neighborhood investment must therefore be transparent, contestable and accountable \citep{kitchin2014data,selbst2019fairness,kroll2017accountable,nist2023airmf,green2022flaws,eubanks2018automating,raji2020closing,mitchell2019model}. Human oversight can itself fail if reviewers over-trust automated recommendations or use them selectively \citep{alonbarkat2023human}. A useful municipal workflow thus needs (a) interpretable outputs and (b) a practical way to decide, case by case, which automated assessments to trust and which to defer to expert judgment. Ensemble disagreement and selective prediction are established ways to estimate uncertainty and defer difficult cases \citep{lakshminarayanan2017simple,geifman2017selective,madras2018predict}, and these ideas are well suited to property assessment, where borderline cases are ambiguous for humans and models alike.

\begin{figure}[t]
\centering
\includegraphics[width=\textwidth]{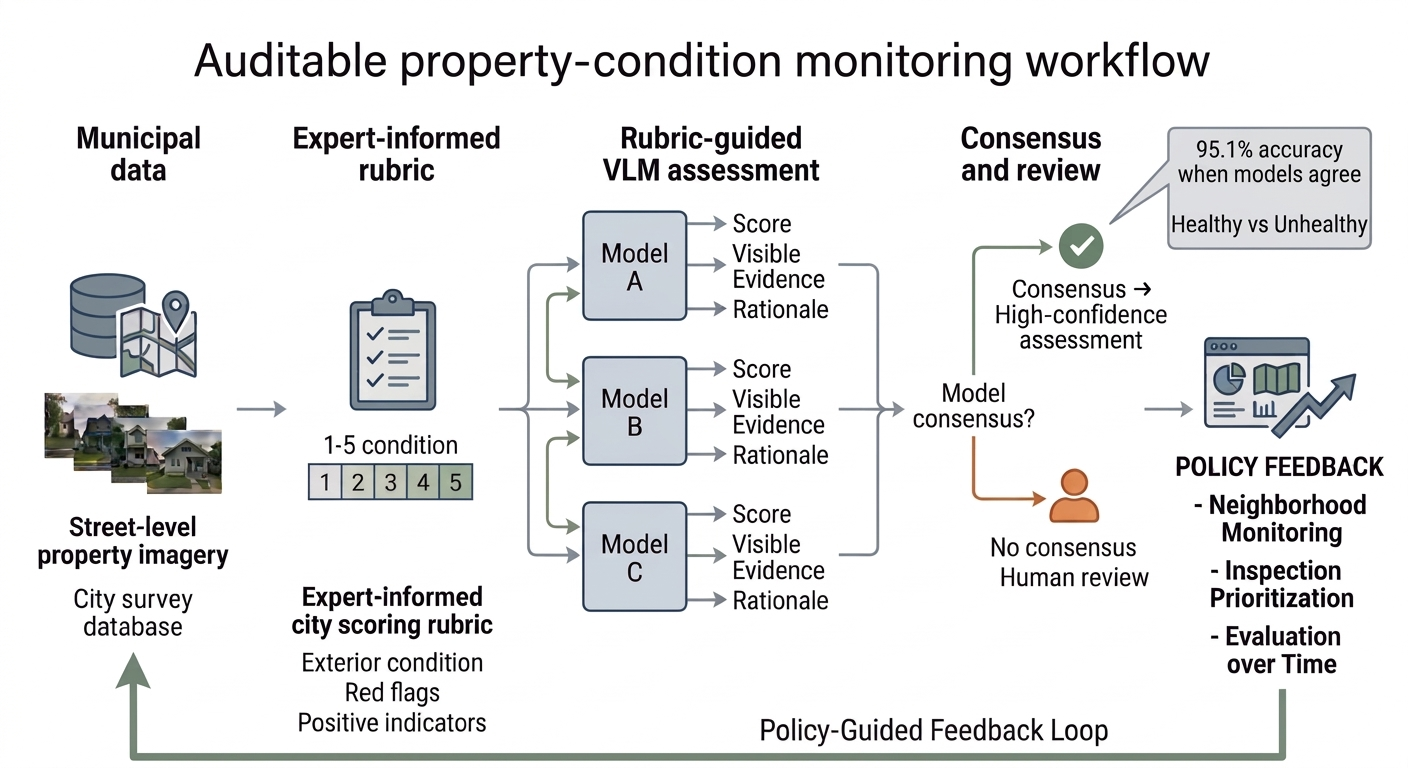}
\caption{\textbf{Auditable workflow for municipal property-condition monitoring.}
Street-level residential imagery is evaluated using an expert-informed city scoring rubric. Multiple vision-language models independently assess each property and return structured outputs, including a condition score, visible evidence, red flags, positive indicators and a short rationale. Model consensus is used as an uncertainty signal: agreed cases are accepted for automated assessment, whereas non-consensus cases are routed to human review. The resulting scores and explanations are designed to support repeat neighborhood monitoring, inspection prioritization and future evaluation of whether policies, investments or interventions are associated with improvement or decline over time.}
\label{fig:workflow}
\end{figure}

Here we develop and evaluate an auditable workflow for municipal property-condition monitoring in collaboration with the City of Des Moines (Fig.~\ref{fig:workflow}). The workflow combines an expert-informed city scoring rubric, rubric-guided vision-language model assessments and model consensus as an uncertainty signal. Each model returns a score and a structured evidence pack (visible evidence, red flags, positive indicators and a short rationale). This allows staff to check an assessment against the image it describes. When the models agree, the assessment can be used directly for monitoring, and when they disagree, the case is routed to human review. We evaluate this workflow for the city of Des Moines, Iowa. 

We evaluate two linked questions. The first is whether agreement among rubric-guided vision-language models can identify assessments consistent enough for a city to use directly, with the remainder routed to human review. The second is whether the resulting citywide indicators recover the neighborhood-scale pattern measured by the municipality's existing survey, and where the two assessments diverge. We address these questions with a held-out expert-labeled benchmark, repeated ensemble runs, citywide scoring of 66,701 residential properties and a block-group comparison with the City's 2022 survey. The contribution is a scalable, inspectable monitoring workflow that other cities can adapt and test, combining automated evidence generation, disagreement-based referral and transparent comparison with an established municipal indicator. Consequential property-level decisions remain with municipal staff.

\section{Results}\label{sec:results}

We evaluated the workflow in two stages, using a 100-image development set to select the prompting configuration and a held-out pilot-area benchmark of more than 1,200 street-level images for the primary evaluation (Methods). Images are scored on the city's five-point rubric and grouped into the three categories used for neighborhood monitoring: healthy (scores 1 and 2), intermediate (score 3) and unhealthy (scores 4 and 5). Accuracy throughout denotes agreement with the city's expert labels.

\subsection{Benchmarking against the city's human raters}

We tested each of the three vision-language models (GPT-5.6 Terra, GPT-5.2 and Gemini-3-Flash) with seven prompt variants (P1 to P7; Methods). The zero-shot prompts (P1 to P3) supply the written rubric without example images, and the few-shot prompts (P4 to P7) include one to eight labeled example images. During prompt selection on the development set, we benchmarked the models against the city's human-rater workflow, which applies the same scoring rubric. Table~\ref{tab:model_accuracy} shows that performance was stronger on the three-class policy scale than on the full five-point ordinal scale. The best single-model configuration reached 82.0\% three-class accuracy, comparable to the human-rater baseline of 78.0\%. Exact five-class scoring remained harder, although GPT-5.6 Terra with P6 reached 64.0\% against the 65.0\% human baseline. We used these development-set values for selection and did not treat them as validation. Specifically, the 82.0\% is the maximum over 21 model-prompt combinations scored on the same 100 images, and Wilson 95\% intervals at $n=100$ span roughly $\pm$8 percentage points. 
P6, selected during the original development phase, also gave the strongest average three-class accuracy across the three deployed models after GPT-5.6 Terra was added, and it retains one labeled example for each score level. This check reused the same 100 images and is likewise in-sample. We report held-out single-model accuracies on the pilot-area benchmark in the next subsection.

\begin{table}[t]
\caption{Classification accuracy by model and prompt strategy on the 100-image development set used for prompt selection (Terra = GPT-5.6 Terra; Gemini = Gemini-3-Flash). Accuracy denotes agreement with the city's expert labels (\%), on the original five-point scoring scale and the three-class policy scale. Prompts P1 to P3 are zero-shot (rubric only, without example images) and P4 to P7 are few-shot, supplying one, two, five and eight labeled example images, respectively. We also used the development set to select the prompt configuration, and these are therefore in-sample estimates. The 95\% Wilson intervals at $n=100$ span approximately $\pm$8 percentage points, and small differences between cells are within sampling error. The intermediate class contributes only 16 images. Held-out single-model accuracies on the pilot-area benchmark are reported in the text.}
\label{tab:model_accuracy}
\begin{tabular}{lcccccc}
\toprule
 & \multicolumn{3}{c}{Five-class accuracy} & \multicolumn{3}{c}{Three-class accuracy} \\
\cmidrule(lr){2-4}\cmidrule(lr){5-7}
Prompt & GPT-5.2 & Gemini & Terra & GPT-5.2 & Gemini & Terra \\
\midrule
P1 zero-shot baseline & 53.0 & 43.0 & 56.0 & 76.0 & 77.0 & 74.0 \\
P2 zero-shot, refined rubric & 41.0 & 58.0 & 51.0 & 72.0 & 78.0 & 76.0 \\
P3 zero-shot, text examples & 47.0 & 56.0 & 47.0 & 76.0 & 75.0 & 75.0 \\
P4 few-shot, 1 image & 54.0 & 51.0 & 56.0 & 78.0 & 74.0 & 80.0 \\
P5 few-shot, 2 images & 60.0 & 53.0 & 55.0 & 80.0 & 80.0 & 73.0 \\
P6 few-shot, 5 images & 56.0 & 58.0 & 64.0 & 78.0 & 82.0 & 80.0 \\
P7 few-shot, 8 images & 53.0 & 59.0 & 62.0 & 78.0 & 79.0 & 81.0 \\
\midrule
Human rater & \multicolumn{3}{c}{65.0} & \multicolumn{3}{c}{78.0} \\
\botrule
\end{tabular}
\end{table}

The three models responded differently when we added labeled example images to the instructions. GPT-5.6 Terra improved from 74.0\% three-class accuracy with the rubric-only prompt to between 80.0 and 81.0\% with P6 and P7, Gemini-3-Flash improved from 77.0\% to 82.0\% with P6, and GPT-5.2 improved from 76.0\% to a peak of 80.0\%. These shifts suggest that example images can help align models with the local scoring rubric. With the prompt configuration fixed, we next consider the question that matters for deployment. Which individual assessments on the held-out benchmark can a city trust without review?

\subsection{Consensus as a triage signal}

All consensus results below use P6, and the pilot-area benchmark base comprises 1,239 images (Methods). Repeating the full ensemble three times gave similar results (consensus coverage 62.6 to 63.8\%, consensus accuracy 75.7 to 80.3\%, binary accuracy 94.1 to 96.3\%; Supplementary Note~5).
Errors were not evenly distributed across condition classes. On the pilot-area benchmark, healthy properties were identified reliably, with per-model per-class accuracy (recall) ranging from 91.3\% to 97.3\% ($n=449$), whereas the intermediate category remained substantially harder, with recall ranging from 23.4\% to 41.5\% ($n=359$). Recall on unhealthy properties ranged from 60.3\% to 73.5\% ($n=431$; Supplementary Note~6).

\begin{figure}[t]
\centering
\includegraphics[width=\textwidth]{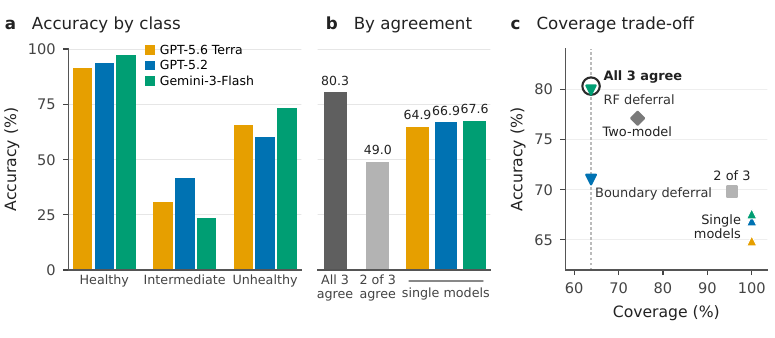}
\caption{\textbf{Consensus as a triage signal on the pilot-area benchmark.}
\textbf{a}, Per-model three-class accuracy by expert-labeled class (base $n$ = 1,239: 449 healthy, 359 intermediate and 431 unhealthy). All three models identify healthy properties reliably but diverge on intermediate and unhealthy properties. \textbf{b}, Accuracy by agreement stratum. Unanimous three-model consensus (n = 790) is substantially more reliable than two-of-three majorities (n = 394) or any single model scoring all images. \textbf{c}, Coverage-accuracy trade-off across trust rules, including looser consensus rules, a two-model ensemble and the strongest single-model deferral signals at matched coverage (Supplementary Notes~7 and~8). RF deferral denotes supervised random-forest deferral (best for Gemini-3-Flash), and boundary deferral denotes boundary-proximity deferral (71.0\% for both GPT-5.2 and Gemini-3-Flash). The dotted line marks the 63.8\% coverage of full consensus. Full consensus outperforms all unsupervised single-model signals and matches supervised random-forest deferral without requiring labeled data; cases without consensus are routed to human review. Exact values for all points are reported in Supplementary Note~7.}\label{fig:consensus}
\end{figure}

Single-model accuracy does not indicate which individual assessments are reliable, and we therefore evaluated agreement among the three models as an uncertainty signal. Overall single-model three-class accuracy was 64.9\% for GPT-5.6 Terra, 66.9\% for GPT-5.2 and 67.6\% for Gemini-3-Flash, below each model's development-set peak, as expected out of sample. All three models assigned the same three-class category to 63.8\% of images (790 of 1,239), and accuracy on this agreed subset was 80.3\% (95\% CI 77.3 to 82.9\%, Fig.~\ref{fig:consensus}). Among non-consensus cases where two models formed a majority, that majority was correct in 49.0\% of cases (193/394, 95\% CI 44.1 to 53.9\%), and the remaining 55 cases had one prediction in each class and no majority. The approximately 31-percentage-point separation between agreed cases and two-of-three cases indicates that consensus can be used to concentrate automated assessment on a more reliable subset and to route ambiguous cases to human review. The agreed subset contained 517 healthy, 50 intermediate and 223 unhealthy predictions, and agreement was thus not confined to clearly healthy properties. However, intermediate properties made up 29.0\% of the benchmark (359/1,239) and only 6.3\% of agreed cases (50/790). This indicates that consensus largely sends the hardest class to review and does not resolve it. Precision also differed by consensus class, with unanimous unhealthy predictions matching the expert label in 92.8\% of cases, unanimous intermediate predictions in 82.0\% and unanimous healthy predictions in only 74.7\% (Supplementary Note~6). Note that the per-class figures above are recalls (the share of each expert class recovered), whereas these are precisions (the share of each unanimous label that is correct). The lower precision of unanimous healthy calls, whose errors fall mostly on properties the city rated intermediate, is the policy-relevant failure mode. A wrong healthy label is accepted without review and can delay attention to a property at risk of decline.

We also evaluated consensus on the binary healthy-versus-unhealthy distinction, which is defined only for the 880 benchmark images whose expert label was healthy or unhealthy. Expert-intermediate images have no binary reference label and are excluded by construction, and not for difficulty. Among these 880 images, all three models assigned the same non-intermediate category in 616 cases (70.0\% coverage). These unanimous decisions matched the expert label in 593 of 616 cases (96.27\%, 95\% CI 94.5 to 97.5\%). This conditioning uses expert labels that are unknown at decision time, and the operational view therefore also matters. Of the 740 unanimous healthy-or-unhealthy predictions in the full consensus set, 593 (80.1\%) matched a healthy or unhealthy expert label. Another 124 fell on expert-labeled intermediate images, for which the binary reference is undefined, and the remaining 23 disagreed with a healthy or unhealthy expert label. On the full five-point scale, consensus predictions fell within one point of the expert score in 96.33\% of the three-class-consensus cases (761/790, 95\% CI 94.8 to 97.4\%). This is a lenient criterion on an ordinal scale, and it is distinct from the binary accuracy above. We report exact five-point consensus statistics in Supplementary Note~7.
\subsection{Citywide application}

We applied the workflow to one street-level image for each of 66,701 residential properties across Des Moines, and GPT-5.6 Terra, GPT-5.2 and Gemini-3-Flash each produced a complete assessment for all properties. The three models assigned the same three-class condition category to 42,799 properties (64.2\%), and the remaining 23,902 properties (35.8\%) were identified for human review. Among the consensus cases, 28,765 properties were classified as healthy, 4,004 as intermediate and 10,030 as unhealthy. Consensus coverage measures the proportion of cases handled consistently and should not by itself be interpreted as accuracy.

Table~\ref{tab:citywide_distribution} shows that the citywide score distributions differed across models. GPT-5.2 assigned the smallest healthy share and the largest intermediate share, and Gemini-3-Flash assigned the largest healthy share and the smallest intermediate share.

\begin{table}[t]
\centering
\small
\caption{Citywide distribution of three-class property-condition predictions. Each model scored the same 66,701 properties. Percentages are within-model shares.}
\label{tab:citywide_distribution}
\begin{tabular}{lrrrr}
\toprule
Model & Scored & Healthy & Intermediate & Unhealthy \\
\midrule
GPT-5.6 Terra & 66,701 & 36,755 (55.1\%) & 13,148 (19.7\%) & 16,798 (25.2\%) \\
GPT-5.2 & 66,701 & 33,753 (50.6\%) & 15,683 (23.5\%) & 17,265 (25.9\%) \\
Gemini-3-Flash & 66,701 & 40,301 (60.4\%) & 9,549 (14.3\%) & 16,851 (25.3\%) \\
\bottomrule
\end{tabular}
\end{table}

\begin{figure}[t]
\centering
\includegraphics[width=\textwidth]{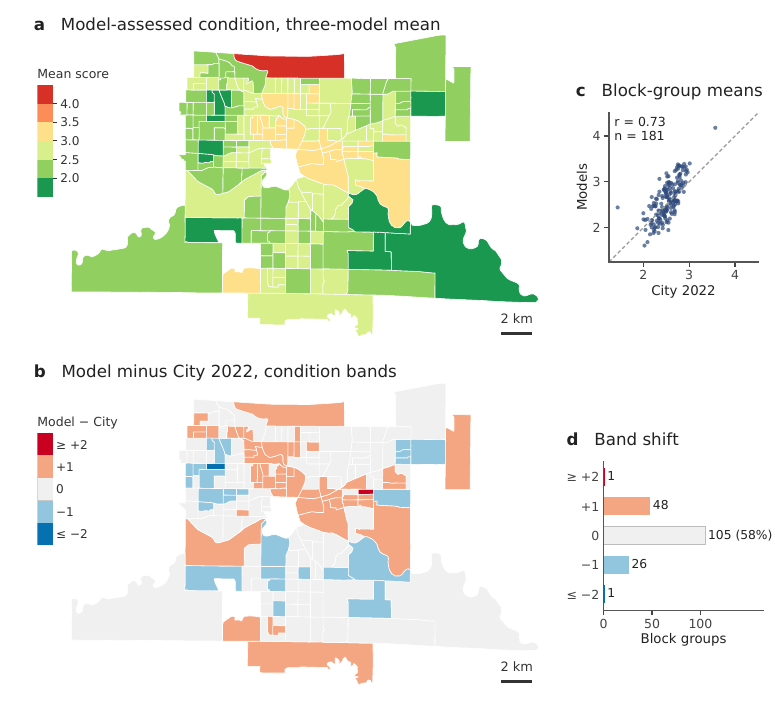}
\caption{\textbf{Citywide model-assessed condition and comparison with the 2022 municipal survey.}
\textbf{a}, Mean three-model condition score for the City-rated houses in each of the 181 compared 2020 Census block groups, mapped in the class breaks the city applies to block-group survey averages. Green indicates healthier scores, and yellow to red indicates more visible distress. \textbf{b}, Difference between the condition band of the three-model mean and that of the 2022 City mean on the same houses. Positive differences (orange to red) indicate worse model-assessed condition, and negative differences (blue) indicate healthier condition. Block groups with fewer than five City-rated houses (10 of 191) are not shown. \textbf{c}, Paired block-group mean scores ($n$ = 181; Pearson $r$ = 0.73, 95\% CI 0.64 to 0.81). The dashed line marks equality. \textbf{d}, Block groups by band difference, with 1, 26, 105, 48 and 1 groups from two-or-more bands healthier to two-or-more bands worse. In total, 58\% fall in the same band and 99\% within one band. The comparison is an aggregate spatial concordance measure and does not validate individual parcel classifications. Only block-group aggregates are displayed.}
\label{fig:city2022}
\end{figure}

To illustrate the geographic pattern of the citywide assessments, we aggregated the mean of the three model scores to 2020 Census block groups, the unit the city already uses to summarize property-condition surveys (Fig.~\ref{fig:city2022}a; Methods). The resulting map reveals spatial variation across the city. Publishing graded condition maps is itself consequential, because urban data systems can reshape how the places they measure are perceived and treated \citep{kitchin2014data}. We therefore show only block-group aggregates on this map, in the city's existing class breaks. We retain the map's healthy/unhealthy vocabulary for consistency with the municipal rubric, and we intend it to signal need for support and investment, and not to grade neighborhood worth.

\subsection{Neighborhood-scale agreement with the city's 2022 survey}

Fig.~\ref{fig:city2022} shows broad neighborhood-level concordance between the citywide assessments and the City's 2022 survey. The models scored the survey's own photographs (EXIF capture dates in a 3,000-image sample fell between April and December 2022), and differences between the two assessments thus reflect scoring and not imagery timing. Across 181 Census block groups covering 63,748 City-rated houses, block-group means of the three-model average correlated with the City's means ($r$ = 0.73, 95\% CI 0.64 to 0.81, block-group bootstrap, Fig.~\ref{fig:city2022}c). Using the City's six condition bands, 105 of 181 groups (58\%) fell in the same band and 179 (99\%) within one band. The mean signed model-minus-City gap was +0.08 points unweighted across groups (95\% CI +0.04 to +0.13; +0.03 house-weighted). Agreement was not confined to one model, with correlations of 0.74, 0.70 and 0.73 for GPT-5.6 Terra, GPT-5.2 and Gemini-3-Flash and differing offsets of +0.10, +0.25 and $-$0.10 (Supplementary Note~11). By band, 49 groups scored worse than the City survey, 105 the same and 27 healthier, and one group in each direction shifted two or more bands (Fig.~\ref{fig:city2022}b,d). This aggregate concordance does not establish parcel-level accuracy. On the same houses, the rounded three-model average matched the City's three-class label for 57.4\% of properties and fell within one point of the five-point score for 92.3\%.

\subsection{Companion web application}

\begin{figure}[!tp]
\centering
\includegraphics[width=0.75\textwidth]{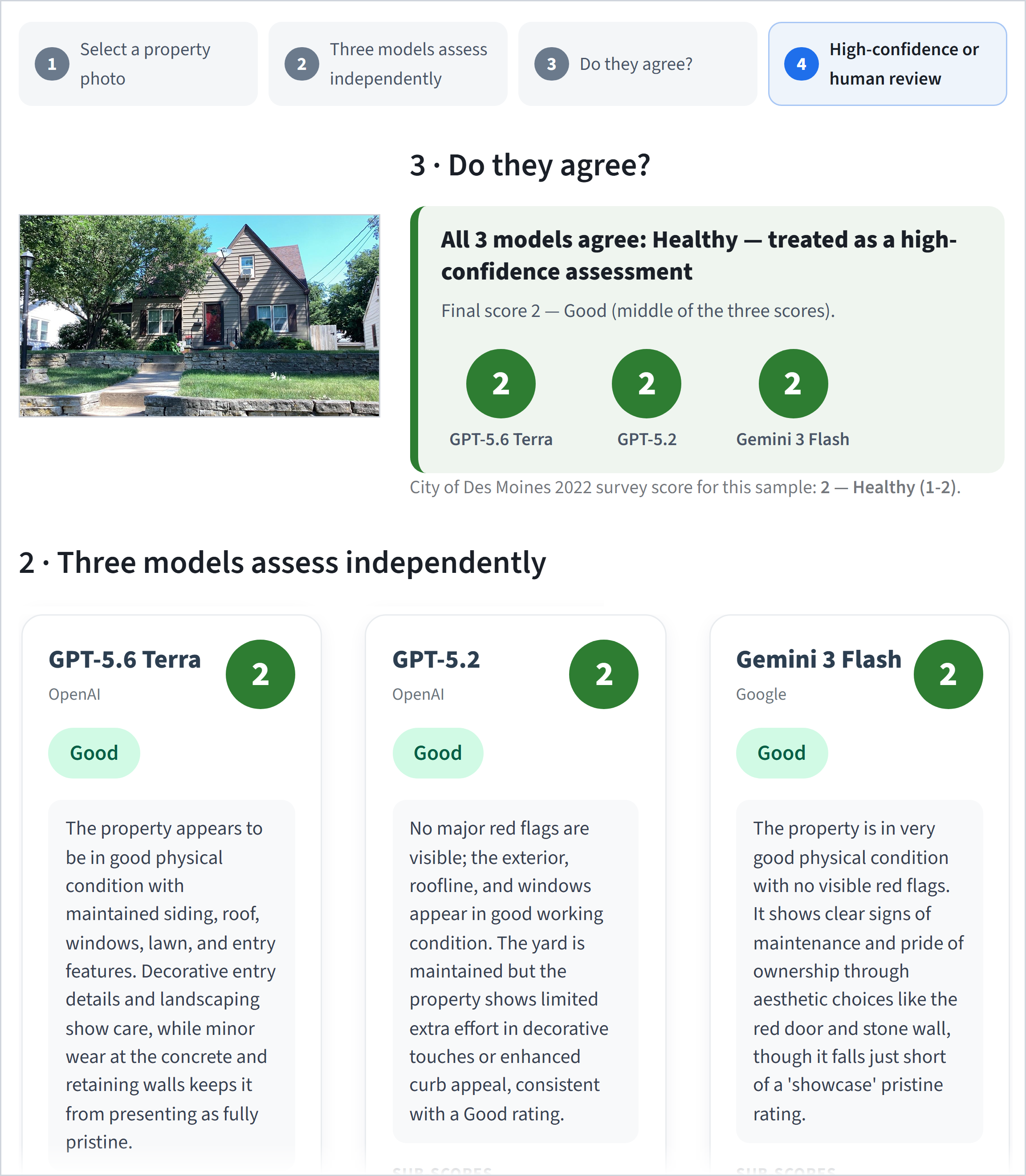}
\caption{\textbf{The companion web application.}
A property from the citywide application assessed in the application's four-step workflow. GPT-5.6 Terra, GPT-5.2 and Gemini-3-Flash each scored the photograph 2 (Good). The case therefore reaches consensus and is accepted as a Healthy assessment without review. The City's expert score (2) is revealed after the assessment for comparison. Each model card gives the score, condition label and rationale, followed by six subcategory scores, red flags, minor issues and positive signs (truncated here). Interface elements are rearranged to fit the page.}
\label{fig:app}
\end{figure}

We released the workflow as a web application that accompanies this paper (Fig.~\ref{fig:app}; a public demonstration is linked under Code availability). A user selects or uploads a photograph, and the three models assess it independently with the benchmark P6 prompt and rubric. The photograph is accepted for monitoring when all three models agree and is routed to human review otherwise. Each model's overall score, condition label, subcategory scores, red flags, minor issues, positive signs and rationale are shown beside the photograph. This allows users to check whether the cited evidence is visible. Batches of up to 100 photographs can be assessed, and an interactive map presents the citywide results aggregated to block groups and grid cells. A staff-only version, access-restricted because it shows house-level locations, adds a review queue of the 23,902 non-consensus properties, a case-review screen and an audit log of staff decisions (Supplementary Note~9). 

\section{Discussion}\label{sec:discussion}

We show that vision-language models are most useful for municipal property assessment when they are embedded in a selective, auditable workflow. On the development set, the best single-model configurations were comparable to the human-rater baseline on the three policy-facing classes, although fine-grained scoring remained less stable than the broader policy categories. This distinction matters for deployment, since cities need stable, repeatable indicators for neighborhood monitoring and program targeting, whereas individual enforcement or investment decisions require finer local judgment. We believe these results support a tiered use case in which automated assessment maintains a frequent citywide signal and human reviewers make the consequential decisions about individual properties.

The strongest operational finding is that model consensus provides a simple uncertainty signal. When all three models agreed on the three-class label, accuracy was 80.3\% on 63.8\% of benchmark images, and was substantially lower when only two models agreed. The net effect on total review effort will depend on local staffing and case mix. An illustrative scenario in Supplementary Note~10 suggests that reviewing only non-consensus properties would require roughly one third of the baseline survey effort. The benchmark itself shows only that consensus identifies a more reliable subset relative to non-consensus predictions. The intermediate class, difficult for models and humans alike, is especially important here. Routing such cases to local reviewers is the governance mechanism that prevents uncertain model outputs from being treated as final judgments. One limitation is that we do not evaluate the review stage itself, including reviewer accuracy, time per case and susceptibility to automation bias, which are failure modes documented for algorithmic oversight \citep{green2022flaws,alonbarkat2023human}.

The citywide application demonstrates the technical feasibility of operating this workflow at municipal scale. The 64.2\% citywide consensus rate was close to the 63.8\% benchmark coverage. This suggests that the review burden implied by the benchmark remained broadly stable at scale. 

The block-group comparison clarifies the intended level of use. The models do not reliably reproduce an individual property's ordinal score. However, their aggregated outputs preserved the neighborhood-scale pattern of the City's 2022 survey ($r$ = 0.73 across 181 block groups; 99\% within one condition band). Municipal monitoring often turns on the relative condition of neighborhoods, whereas property-specific interventions require further verification. This correspondence indicates that the automated measure captures a municipal-scale signal familiar to local planners. Note that it is not 99\% accuracy, and it does not validate individual consensus predictions.

The reference labels also have limits. We evaluate against the city's operational scores, which trained staff assigned in a single pass without adjudication across multiple raters. The human-rater baseline on the same task was 78.0\% on the three-class scale. Studies of virtual neighborhood audits likewise report meaningful variation across raters and items even under standardized protocols \citep{mooney2014validity}. No multi-rater reliability estimate exists for the benchmark labels themselves. As a result, the label-noise ceiling on measurable agreement is unquantified. The 78.0\% human-rater figure comes from the 100-image development set. It gives context for the 80.3\% consensus accuracy, although the two figures are not directly comparable. Property-condition assessment is best understood as a task with irreducible ambiguity at category boundaries. 

In the city's operational review of the citywide comparison, staff noted examples of neighborhoods where the models assessed visible condition as healthier than the 2022 City scores, including areas on the east side of the city that staff characterized as lower-income. Staff also noted other neighborhoods where the model assessment was less healthy than the historical City score, including areas they characterized as more affluent (Fig.~\ref{fig:city2022}b). This is consistent with documented effects of neighborhood composition on condition perception \citep{sampson2004seeing}, although these differences can also reflect model error, how the rubric was applied or variability in human scoring. 

These comparisons rest on scores attached to individual homes. Privacy and data security were therefore central concerns in developing the workflow. The development and benchmark images were provided in anonymized form and identified only by unique image IDs. The citywide operational analysis linked assessments to parcel coordinates within a private, access-controlled workspace. No parcel-level locations or scores are reported in this paper, and the spatial figure uses block-group-level aggregation. Within the city, parcel-level scores and rationales are designed as decision-support signals for prioritizing staff review, and not as evidence of code violations or a trigger for enforcement cases. Contestability in the current application runs through staff review, and mechanisms for property owners or residents to learn of and challenge a score remain to be designed with the city. Open-weight vision-language models can in principle be hosted locally, which avoids transmitting resident imagery to external providers. In our testing, such models were not yet accurate enough for this task, although they remain a promising direction for privacy-sensitive deployment.

The workflow opens a practical path toward more frequent neighborhood monitoring. We do not evaluate temporal change directly, because both the benchmark and citywide application are cross-sectional. We believe a rubric-guided, human-in-the-loop assessment process can be made more selective and more auditable than manual survey alone, and the scenario in Supplementary Note~10 suggests it could also be faster. If applied repeatedly to comparable imagery, the same workflow could help cities ask whether revitalization programs, inspection strategies, housing investments or other interventions are associated with improvement or decline. Repeat use also requires a stable instrument, because provider-hosted models change over time. We recommend that monitoring deployments (a) pin model versions where providers allow, (b) re-score a fixed anchor set of images at each wave to detect drift, and (c) recalibrate when drift appears. If their accuracy improves, open-weight models that can be frozen and hosted locally are the natural long-run path to instrument stability.

Repeat use also depends on the imagery itself, including capture timing, seasonal vegetation and occlusion by trees or parked vehicles. The current output schema requires a score even when a facade is partly obscured, and we recommend reporting image capture windows and adding a ``not assessable'' option for deployment.

Another city could (a) apply its own rubric and repeat prompt selection, (b) require several models to agree, (c) route disagreements to staff, and (d) report both agreement on a locally labeled benchmark and a block-group comparison with its own survey. Additional studies across cities with different housing stocks, imagery sources and policy priorities would help assess how much local calibration is needed. We believe that this approach could inform urban sustainability policy by helping cities monitor visible exterior condition at scale, building on the rubrics, staff and neighborhood reporting units that a city with such a survey already has. We envision this workflow to complement (and not replace) municipal surveys and local expert judgment.

\section{Methods}\label{sec:methods}

\subsection{Study area and image sample}

The evaluation used residential property imagery from Des Moines, Iowa, where the city conducted a 2022 citywide exterior property survey covering 74,535 properties. From this source, we used a development set of 100 expert-labeled residential images for prompt selection, selected from the city's street-level survey photographs. This set was stratified across the five-point condition scale to ensure that each score level was represented. When mapped to the three-class scheme used for neighborhood monitoring, it contained 43\% healthy properties (scores 1 and 2), 16\% intermediate properties (score 3) and 41\% unhealthy properties (scores 4 and 5).

For the primary evaluation, we assembled a larger pilot-area benchmark of street-level residential images from a Des Moines area that the City identified as a pilot for neighborhood condition monitoring. This benchmark, which comprised 1,280 street-level images, was kept separate from the prompt-selection set. Of these, 1,239 images received a complete set of predictions from all three models and form the analysis base. The 41 images without a complete prediction set were dropped solely because at least one model returned no parsable response; they were not excluded on the basis of content or difficulty. In deployment, an image for which a model returns no parsable response is treated as a non-consensus case and is routed to human review instead of being dropped. As with the development set, reference condition labels were assigned by expert review using the municipal five-point rubric. The benchmark was assembled from a single pilot area and was not sampled to match citywide condition prevalence, and its class proportions thus reflect the condition mix of that area. We therefore report the separate 66,701-property citywide application as an operational scaling analysis, and it does not substitute for the expert-reviewed benchmark.
For the citywide application, one street-level image was selected for each of 66,701 residential properties from the same municipal imagery program. GPT-5.6 Terra, GPT-5.2 and Gemini-3-Flash independently assessed these images using P6 and the same five-point rubric and three-class aggregation used in the benchmark. All three models returned a valid score for all included properties. We designated a property as a consensus case when all three models assigned it to the same condition group: healthy (scores 1 and 2), intermediate (score 3) or unhealthy (scores 4 and 5).

City staff established the reference labels by scoring each property with the municipal exterior-condition rubric. These labels reflect the city's operational scoring practice, in which trained staff scored each property in a single pass, without multi-rater adjudication. We therefore report model performance throughout as agreement with these expert labels. A property score is based on visible assessment of roof and gutter condition, siding and exterior structure, entryway or porch, windows and lot conditions such as landscaping, driveway condition and clutter. A visible deficiency in these elements constitutes a red flag when it is strong enough to affect the overall condition score. Minor issues, such as seasonal landscaping effects or light cosmetic wear, are distinguished from red flags. Exterior curb-appeal features such as house numbers, maintained window treatments and seasonal decorations can help distinguish the strongest condition scores. Additional red-flag summaries and representative model outputs are provided in Supplementary Notes~3 and~4.

\subsection{Expert-informed scoring rubric}

The property scoring rubric was developed by the consulting firm czbLLC and introduced to the City of Des Moines in 2018 as part of a year-long evaluation of the city's neighborhood revitalization program \citep{czb2018nrp}. The core rubric has remained largely unchanged in municipal use, and city staff helped refine its wording for structured model assessment. Each surveyed property is scored on a five-point ordinal scale (Table~\ref{tab:rubric}). In the city's operational workflow, individual property scores are aggregated at the census block-group level to support a neighborhood typology used for stabilization, revitalization and inclusive quality-of-life strategies.

\begin{table}[t]
\caption{Five-point property-condition scoring rubric.}
\label{tab:rubric}
\begin{tabular}{clp{8.2cm}}
\toprule
Score & Label & Description \\
\midrule
1 & Very healthy & Roof, porch, windows, yard and finish details are in strong condition, with clear evidence of active upkeep and curb appeal. \\
2 & Healthy & Generally good condition with only minor flaws such as slight fading or minor yard neglect; maintenance is visible but not perfect. \\
3 & Intermediate & No severe red flags, but no clear evidence of recent maintenance; the property appears neutral and could improve or decline depending on continued care. \\
4 & Slipping & One or two notable red flags, such as peeling paint, damaged porch elements, worn roof condition or an unkempt yard. \\
5 & Unhealthy & Three or more strong red flags, such as roof damage, missing siding, trash, broken windows or severe overgrowth; prolonged neglect is visible. \\
\botrule
\end{tabular}
\end{table}

For policy-facing analysis, we also report results on a three-class aggregation: healthy (scores 1 and 2), intermediate (score 3) and unhealthy (scores 4 and 5). Six subcategories are scored individually on the same 1 to 5 scale: general exterior condition, porch or entryway, landscaping, roof and gutters, windows and exterior curb-appeal or personal touches.

\subsection{Vision-language models and prompt variants}

We evaluated three vision-language models, i.e., systems that jointly interpret images and written instructions \citep{radford2021learning}. These are (a) GPT-5.6 Terra, the lower-cost model of the GPT-5.6 family, accessed through the OpenAI Responses API (\texttt{gpt-5.6-terra}) \citep{openai2026gpt56,openai2026models}, (b) GPT-5.2, accessed through the OpenAI API (\texttt{gpt-5.2-2025-12-11}) \citep{openai2025gpt52,openai2026models}, and (c) Gemini-3-Flash, accessed through the Google Generative AI API (\texttt{gemini-3-flash-preview}) \citep{google2025gemini3flash,google2026geminiapi}. We tested each model with seven prompt variants organized into zero-shot and few-shot families (Table~\ref{tab:prompts}) \citep{schulhoff2024prompt}. The zero-shot baseline (P1) uses the original rubric wording, whereas the few-shot prompts (P4 to P7) use a refined rubric, and zero-shot-to-few-shot differences thus reflect a combination of the added example images. The refined-rubric zero-shot prompts (P2 and P3) allow the two effects to be distinguished. We selected P6 during the original development phase. Complete prompt templates and example structured outputs are provided in the Supplementary Information.

\begin{table}[t]
\caption{Prompt variants evaluated in the benchmark.}
\label{tab:prompts}
\begin{tabular}{clcl}
\toprule
ID & Type & Images & Description \\
\midrule
P1 & Zero-shot & None & Baseline rubric with red-flag counting \\
P2 & Zero-shot & None & Expanded intermediate-class definition \\
P3 & Zero-shot & None & Rubric with textual example descriptions \\
P4 & Few-shot & 1 & Single intermediate-class example \\
P5 & Few-shot & 2 & Score 2 and score 3 examples \\
P6 & Few-shot & 5 & One example per score from 1 to 5 \\
P7 & Few-shot & 8 & Full coverage with additional boundary examples \\
\botrule
\end{tabular}
\end{table}

In the zero-shot setting, the model received the target image and a written description of the scoring rubric, but no labeled example images. In the few-shot setting, we sent labeled example images with the target image in a single multimodal request, a common strategy for adapting foundation models through in-context examples \citep{brown2020language}. We paired each example image with its expert-assigned score, class label and a short description of visible features (Supplementary Note~2). All prompts instructed the model to return a structured JSON object containing an overall score, a three-class label, six subcategory scores with explanations, red flags, minor issues, positive indicators and a short rationale.

\subsection{Uncertainty quantification and model consensus}\label{sec:uq}

We evaluated uncertainty signals because a municipal workflow must distinguish cases suitable for automated handling from cases requiring expert review. The primary approach used in the Results is multi-model consensus, following the broader use of ensemble agreement and disagreement as practical uncertainty signals \citep{lakshminarayanan2017simple}. For each image and prompt, we compared the three-class predictions from GPT-5.6 Terra, GPT-5.2 and Gemini-3-Flash, and we considered an image an agreed case when all three models predicted the same class. In the proposed workflow, agreed cases were treated as high-agreement assessments usable without review, and non-consensus cases were routed to human review. Note that agreement measures consistency among models. The models may share training data and learned aesthetic priors, and unanimity therefore cannot be relied on to detect bias common to the ensemble. This approach is related to selective prediction and learning-to-defer methods, where systems make predictions only for cases judged sufficiently reliable and defer uncertain cases for review \citep{geifman2017selective,madras2018predict}. Ablations of the trust rule and of the ensemble composition are reported in Supplementary Note~7.

We also evaluated single-model uncertainty signals derived from the structured outputs. These included subscore variance, subscore range, the absolute gap between the overall prediction and the mean subscore, and proximity to the three-class decision boundaries at 2.5 and 3.5, similar in spirit to margin-based uncertainty measures used in active learning \citep{settles2009active}. We also used a combined heuristic score based on normalized variance, range, boundary proximity and prediction-average gap. Additional data-driven approaches included a random forest classifier with five-fold cross-validation \citep{breiman2001random}, isolation forest anomaly detection \citep{liu2008isolation}, prototype distance in subscore space and subscore entropy \citep{shannon1948mathematical}. These approaches are summarized in Supplementary Note~8 and remain useful when only one model is available; model consensus outperformed every unsupervised single-model signal and matched a supervised random forest trained on expert labels, without requiring labeled data.

To assess run-to-run stability, we executed the full three-model ensemble three independent times on the pilot-area benchmark. We ran the two OpenAI models at low reasoning effort, a setting for which the API fixes the sampling temperature at 1, and run-to-run variation on identical inputs thus reflects sampling stochasticity. The full decoding configuration used for all three models is reported in the code repository. For non-consensus cases, reported accuracy refers to the two-of-three majority prediction.

Confidence intervals reported for headline proportions are 95\% intervals computed with the Wilson score method \citep{wilson1927probable}. This method remains reliable for binomial proportions at small sample sizes and for values near 0 or 1, unlike the standard normal approximation. The intervals treat each image as an independent observation and are computed within a single run. Thus, they capture binomial sampling uncertainty only and exclude run-to-run decoding stochasticity, which we report separately as the cross-run range (Supplementary Note~5). 

\subsection{Evaluation metrics}

We report classification accuracy, defined throughout as agreement with the city's expert labels, at two granularities: (a) exact agreement with the original five-point score and (b) agreement with the three-class policy scale. For the consensus workflow, we report the agreement rate, the accuracy among agreed cases and the accuracy among disagreement cases for comparison. The human rater baseline reported in the Results is the comparison baseline available for the same 100-image development set. Per-class results (Supplementary Note~6), prompt details and supplementary examples are provided in the Supplementary Information.

\subsection{Citywide spatial aggregation}

For citywide mapping, we assigned each property to the 2020 Census block group containing its parcel coordinates (66,493 of 66,701 properties fell within a block group) and calculated mean five-point scores within block groups. Some block groups extend beyond the city limits because Census boundaries are built from underlying blocks and not from municipal boundaries. We suppress sparse block groups to avoid unstable local summaries and disclosure of sparse parcel-level patterns, and 182 of the 191 block groups contain at least ten scored properties. The citywide map (Fig.~\ref{fig:city2022}a) shows the mean per-property three-model score over the City-rated houses in the 181 block groups entering the survey comparison described below. This ensures that panels a and b of Fig.~\ref{fig:city2022} summarize identical house sets. We mapped the means using the class breaks the city applies to block-group survey averages ($<$2.0, 2.0 to 2.49, 2.5 to 2.99, 3.0 to 3.49, 3.5 to 3.99 and $\geq$4.0). The map is descriptive and cross-sectional, and it visualizes the spatial distribution of model-assessed exterior condition but does not estimate temporal change or policy effects.

\subsection{Block-group comparison with the 2022 survey}

Each citywide photograph is an attachment of a 2022 survey record, and no address or spatial matching was required. We linked model assessments to City scores through the survey record GlobalID and parcel GUID (one photograph per parcel, the earliest attachment). The models scored the survey's own photographs and the model and City scores thus describe the same image. Of the 66,701 scored properties, 63,939 have a City score, and 63,748 of these fall in the 181 block groups with at least five City-rated houses. All 181 also contain at least ten, and the comparison is therefore unchanged at the map's ten-property threshold. Within each block group, the City mean and the model means average the same houses, and for the three-model average, we averaged scores per house before averaging across houses. The signed gap is the model mean minus the City mean (positive indicating worse model-assessed condition), and we report it both unweighted across the 181 block groups and weighted by the number of City-rated houses. We assigned condition bands after computing block-group means, using the city's six class breaks. Confidence intervals are percentile bootstrap intervals from 2,000 resamples drawn at the block-group level. Per-model statistics, house-level agreement and a cutoff sensitivity check are reported in Supplementary Note~11.

\subsection{Web application}

We implemented the application in Python \citep{python2026docs} as a Streamlit web application \citep{streamlit2026docs} and deployed it with Docker \citep{docker2026docs}. It calls the three models through their provider APIs \citep{openai2026models,google2026geminiapi} with the P6 prompt and five-point rubric used in the benchmark, and it applies the same three-class consensus rule. Access to the full application requires an account; the public demonstration needs no sign-in and makes no model calls. Read-only accounts see only block-group and grid aggregates of the citywide results, and photographs uploaded for batch analysis are deleted after 30 days. Prompt templates are kept separate from the interface, and models or prompts can thus be revised without changing the workflow.

\subsection{Ethics}

This study analyzed street-level photographs of residential building exteriors collected by the City of Des Moines. The development and benchmark images were provided to us in anonymized form, identified only by unique image IDs. The citywide analysis linked assessments to parcel coordinates within a private, access-controlled workspace. We did not analyze images of identifiable individuals, and we do not disclose parcel-level locations or scores in this article. Data collection and use were governed by a data agreement with the City of Des Moines. The research analyzed anonymized imagery of building exteriors and did not involve human participants or their identifiable data. 

\subsection{Use of AI tools}

We used LLM support for editing the language during manuscript preparation. All authors reviewed the resulting text and take responsibility for the content.

\backmatter

\bmhead{Data availability}

The residential imagery, parcel coordinates and parcel-level labels used in this study were collected by the City of Des Moines and provided to us under a data agreement. We cannot release these data publicly because they identify and score individual residential properties. Requests for access should be sent to A.M. (ajminhas@dmgov.org) at the City of Des Moines, Development Services. The block-group-level data underlying Fig.~\ref{fig:city2022} are available. The values plotted in Fig.~\ref{fig:consensus} are reported in the main text and in Supplementary Notes~6 and~7.

\bmhead{Code availability}

Code for the evaluation workflow, including the benchmark and citywide scoring scripts and the analysis code used to compute the reported metrics, is available at \url{https://github.com/baskargroup/des-moines-property-assessment}. A public demonstration of the web application, which replays the three models' saved assessments of sample photographs and shows the aggregated citywide map without calling the models, is available at \url{https://huggingface.co/spaces/BGLab/des-moines-property-demo}.
The prompt templates are reproduced in Supplementary Note~1. The repository does not include municipal imagery, parcel coordinates or labels, which are subject to the data-use constraints described above. Note that the three models are commercial services accessed through provider APIs, using the identifiers listed in Methods. Providers may change or retire these models, which can limit exact reproduction.

\bmhead{Acknowledgements}

We thank the City of Des Moines, and in particular the Development Services staff, for collecting the property survey data, assembling the imagery and labels, and supporting this collaboration. This work was supported by Iowa State University and the Translational AI Center (TrAC) at Iowa State University.

\bmhead{Author contributions}

H.Z., A.B., A.M. and B.G. conceptualized the study. H.Z., A.B. and B.G. developed the methodology. H.Z. developed the software, including the evaluation pipelines and the web application, performed the experiments and formal analysis, curated the data and prepared the visualizations. A.M. provided the municipal imagery, labels, scoring rubric and example images, contributed to data curation and validated the expert labels and few-shot examples. A.B. and B.G. supervised the work. B.G. acquired funding and administered the project. H.Z. wrote the original draft, and all authors reviewed and edited the manuscript.

\bmhead{Competing interests}

The authors declare no competing interests.

\bibliography{nature_cities/references}

\clearpage

\end{document}